\documentclass[10pt,twocolumn,letterpaper]{article}
\usepackage[T1]{fontenc}
\usepackage[utf8]{inputenc}
\usepackage[letterpaper,top=0.95in,bottom=1in,left=0.8in,right=0.8in,columnsep=0.3in]{geometry}
\usepackage{newtxtext,newtxmath}
\usepackage{microtype}
\usepackage{amsmath,bm,graphicx,booktabs,multirow,array,enumitem,xcolor,titlesec,caption}
\usepackage[numbers,sort&compress]{natbib}
\usepackage[colorlinks,allcolors=blue!50!black]{hyperref}
\usepackage[capitalise,noabbrev]{cleveref}
\titleformat{\section}{\large\bfseries}{\thesection.}{0.5em}{}
\titleformat{\subsection}{\normalsize\bfseries}{\thesubsection.}{0.5em}{}
\titlespacing*{\section}{0pt}{1.6ex plus .4ex}{0.8ex}
\titlespacing*{\subsection}{0pt}{1.2ex plus .3ex}{0.5ex}
\newcommand{\para}[1]{\smallskip\noindent\textbf{#1}\enspace}
\newcommand{\fail}[1]{\textcolor{red!70!black}{\underline{#1}}}
\hypersetup{pdftitle={Interpretable Behavior Planning for Long-Tail Urban Driving},pdfauthor={Binwen Liu, Tianyu He}}
\title{\vspace{-1.2em}\textbf{Interpretable Behavior Planning for Long-Tail Urban Driving}\vspace{-0.3em}}
\author{Binwen Liu\qquad Tianyu He\\[2pt]
Institute of Artificial Intelligence and Robotics, Xi'an Jiaotong University}
\date{}
\begin{document}
\twocolumn[{\maketitle\vspace{-2.4em}
\begin{center}\begin{minipage}{0.86\textwidth}\small
\centerline{\textbf{Abstract}}\smallskip
Long-tail urban situations, such as road closures, standoffs in narrow passages and frozen sensor streams, require maneuvers beyond ordinary lane following. We present a modular driving system that addresses them through explicit behavior selection. A rule-based selector with fixed priorities maps an interpretable scene state to a driving behavior. On-road behaviors are planned in the Frenet frame, while low-speed behaviors combine geometric arc templates with Hybrid A* search and verify the swept vehicle footprint against LiDAR returns. Perception relies mainly on geometric methods, and a frozen road-segmentation network is fused with LiDAR to localize work-zone boundaries. The selected behavior and the active speed constraint are logged during driving, so that decisions can be traced to their cause. The system received Second Prize at the Intelligent Vehicle Future Challenge (IVFC) 2026, passing 42 of 45 evaluated short cases on the hidden finals map with an overall score of 85.50. We further analyze the remaining failures, which concern work-zone clearance, narrow-road interaction, localization drift and parking on the continuous route.
\end{minipage}\end{center}\vspace{1.4em}}]
\renewcommand{\thefootnote}{}
\footnotetext{Preprint. This work received Second Prize at the Intelligent Vehicle Future Challenge (IVFC) 2026. Code: \url{https://github.com/Binwen6/ivfc-2026-iair}.}
\renewcommand{\thefootnote}{\arabic{footnote}}

\section{Introduction}
Urban driving consists largely of lane following, gap keeping and compliance with traffic signals. Long-tail situations, including road closures, oncoming traffic in narrow passages, occluded pedestrians and sensor failures, occur rarely and differ widely in the maneuvers they require. A closure may require reversing and rerouting, whereas a frozen sensor stream requires a safe stop at the roadside. Handling such situations reliably remains a challenge for automated driving.

End-to-end driving models have advanced rapidly on closed-loop benchmarks~\cite{chitta2023transfuser,hu2023uniad,jiang2023vad,nguyen2026lead}. However, long-tail situations are sparsely represented in training data, and failures of a learned policy are difficult to localize and correct. Rule-based planning remains competitive when a map is available: a centerline-based planner outperformed learned planners in closed-loop evaluation on nuPlan~\cite{dauner2023parting}, and a modular system led the CARLA Leaderboard~2.0 challenge~\cite{zhang2024modular}.

This paper presents the system developed for the Intelligent Vehicle Future Challenge (IVFC) 2026, a closed-loop competition in CARLA~\cite{dosovitskiy2017carla}. The competition evaluates long-tail scenarios at increasing difficulty levels, both as separate short cases and along a continuous route. The main design elements are as follows.

\begin{itemize}[leftmargin=1.2em,itemsep=1pt,topsep=2pt]
\item \textbf{Explicit scene state.} Localization, obstacles, work-zone edges, traffic signals, the lane graph and sensor health are represented in a common state with physical units, which serves as input to all planners.
\item \textbf{Prioritized behavior selection.} Behaviors are ranked by urgency, and the triggered behavior with the highest priority controls the vehicle. The source of a command is therefore unambiguous.
\item \textbf{Motion planning for on-road and low-speed behaviors.} On-road behaviors are planned in the Frenet frame under lateral and speed constraints. Low-speed behaviors use a maneuver planner that searches forward and reverse motion and verifies the swept vehicle footprint.
\end{itemize}

We report official results for both finals submissions by scenario and level, evaluate the final version at relocated event positions, test the learned work-zone classifier on held-out towns, and analyze the unresolved cases.

\begin{figure*}[t]
\centering
\includegraphics[width=\textwidth]{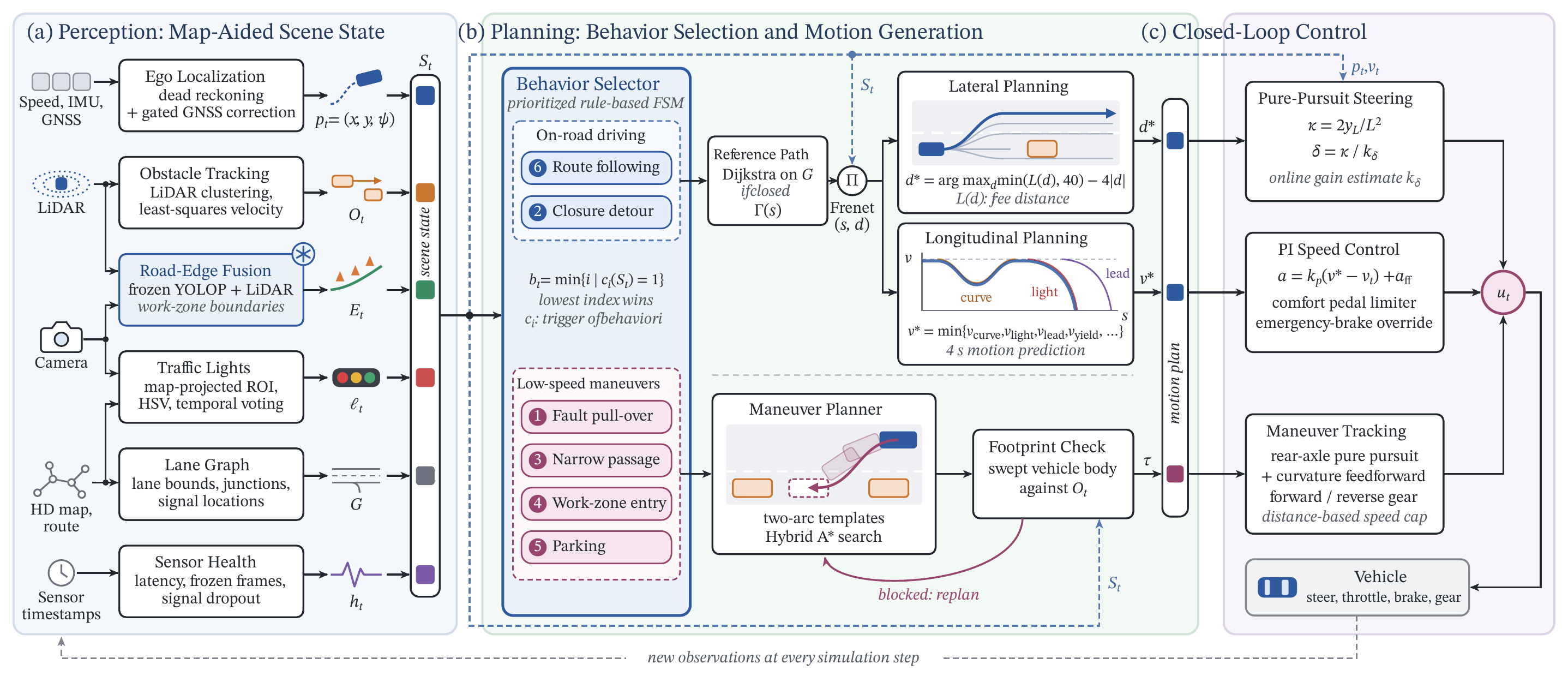}
\caption{\textbf{System overview.} (a)~Perception estimates the scene state $S_t$: ego pose $\bm p_t$, tracked obstacles $O_t$, work-zone edges $E_t$, signal state $\ell_t$, lane graph $G$ and sensor health $h_t$. (b)~A prioritized selector determines the active behavior $b_t$. On-road behaviors plan a lateral offset $d^*$ and a target speed $v^*$ along a reference path. Low-speed behaviors plan a maneuver path $\tau$ and verify the swept footprint. (c)~Tracking controllers compute the command $\bm u_t$. The closed loop runs at 20\,Hz in simulation.}
\label{fig:framework}
\end{figure*}

\section{Related Work}
\para{Modular driving systems.} The DARPA Urban Challenge established the layered design of perception, behavioral reasoning, motion planning and control~\cite{urmson2008boss,montemerlo2008junior}, surveyed in~\cite{paden2016survey}. Later work organized behaviors in hierarchies in which each behavior states when it may start and when it may continue~\cite{orzechowski2020decision}, and added verification and fallback layers~\cite{spieker2025better}. Our selector is simpler: it uses a fixed priority list, and safety checks are performed in the motion planner. Formal safety models~\cite{shalev2017rss} address responsibility between road users, which we do not model.

\para{Motion planning.} We rely on established components: trajectory planning in the Frenet frame~\cite{werling2010frenet}, shortest paths on a graph~\cite{dijkstra1959note}, Hybrid A* search~\cite{dolgov2010path}, arc-based paths for vehicles that drive in both directions~\cite{reeds1990optimal}, and pure pursuit~\cite{coulter1992pure}. Our contribution lies in their assignment to behaviors and in the verification of planned maneuvers against raw range data.

\para{End-to-end driving.} UniAD~\cite{hu2023uniad} and VAD~\cite{jiang2023vad} train perception and planning jointly. TransFuser~\cite{chitta2023transfuser} and its successors~\cite{jaeger2023hidden,zimmerlin2024hidden,nguyen2026lead} learn from a privileged expert in CARLA. These methods need large demonstration sets. Our system uses no driving demonstrations; the only trained component is a linear classifier for work-zone patches.

\para{Closed-loop evaluation.} nuPlan~\cite{caesar2021nuplan} tests planners on logged scenes and Bench2Drive~\cite{jia2024bench2drive} evaluates end-to-end models on short interactive CARLA routes. IVFC combines short single-event cases with a continuous route and therefore also tests whether a vehicle resumes normal driving after an unusual maneuver.

\section{Task}
\label{sec:task}
\para{Interface.} At every 0.05\,s step the agent receives sensor data and returns steering, throttle, brake and gear. The vehicle carries six cameras, a 32-beam LiDAR, five radars, GNSS, an IMU and a speedometer. An OpenDRIVE map, a nominal route and task messages such as a new destination are provided. We use the cameras, LiDAR, GNSS, IMU and speed; radar only serves as a secondary check of lane occupancy after a detour. No ground-truth object or signal states are available.

\para{Scenarios.} The ten scenarios are listed in \cref{tab:official}. S1--S3 and S9 test interaction with other road users. S4--S6 change the route or the destination. S7 and S8 degrade localization and sensor timing. S10 injects a persistent fault: the vehicle must pull over, wait for recovery and continue. Difficulty rises from L1 to L5.

\para{Finals.} The finals use a hidden map. The short test runs each scenario from L1 upward and stops at the first failed level, so later levels receive zero. The long test covers all events along a continuous route. Each team was allowed two valid submissions, of which the better counted.

\para{Case score.} The result files report a base score $B$, a penalty factor $P$, a success indicator and a comfort score $C$. The published values of all 91 evaluated cases and route events in our two submissions are reproduced by
\begin{align}
s &= \tfrac{1}{7}\left(5BP + 100\cdot\mathbb{1}[\text{success}] + C\right),\\
P &= \left(1 + 0.4\,n_\text{red} + 0.7\,n_\text{veh} + 0.6\,n_\text{obj}\right)^{-1},
\end{align}
with $n_\text{red}$ red-light violations, $n_\text{veh}$ vehicle collisions and $n_\text{obj}$ collisions with other objects. A scenario score weights L1--L5 by 0.10, 0.15, 0.20, 0.25 and 0.30. We recovered these expressions from the returned files. The organizers combine the short score, the long-route score and a capability-boundary score $Q$ into the total.

\section{Method}
\Cref{fig:framework} shows the system. At time $t$ perception produces
\begin{equation}
S_t = \{\bm p_t,\, O_t,\, E_t,\, \ell_t,\, G,\, h_t\},
\end{equation}
the selector maps $S_t$ to a behavior $b_t$, and the planner of that behavior produces either $(d^*, v^*)$ or a path $\tau$ for the controller.

\subsection{Scene State}
\para{Ego localization.} The pose is integrated from wheel speed and yaw rate at the rear axle. GNSS corrects it only when both estimates agree. With $\delta$ the distance between a GNSS fix and the prediction and $x$ the distance driven since the last accepted fix, a fix is accepted if
\begin{equation}
\delta \le 0.30 + 0.012\,x \quad [\text{m}],
\end{equation}
and is then blended in with a 4\,s time constant. A drifting receiver is thus rejected while the vehicle continues on dead reckoning. If the rejected fixes keep a constant offset smaller than 1.2\,m over 4\,s of driving, the error is attributed to dead reckoning and the offset is applied.

\para{Obstacles.} Ground height is the local minimum over 1\,m cells. Returns 0.30--2.8\,m above it are grouped by connected components on a 0.4\,m grid. Tracks are associated by nearest neighbor, and velocity is a least-squares fit to one second of centroids. An object counts as moving only after its speed exceeds 1\,m/s with at least 0.8\,m displacement for 0.4\,s, which suppresses apparent motion caused by sparse sampling.

\para{Work-zone edges.} Cones and barriers define a temporary lane that the map does not contain. LiDAR returns 3--18\,m ahead are grouped in 0.28\,m ground patches. Each patch has 17 features: geometry and intensity (7), color and local contrast from the calibrated front image (7), and three values sampled from the road mask of YOLOP~\cite{wu2022yolop}, which we use with its published weights and without fine-tuning. Logistic regression gives the probability that a patch belongs to construction equipment. A patch enters $E_t$ only if at least two earlier views, taken after the vehicle had moved 0.28\,m or more, contain a patch within 0.19\,m. If the network is unavailable, a 14-feature classifier without the road mask takes over.

\para{Traffic lights.} The map gives the signal position, which is projected into the image to define a small search region from 48\,m before the stop line. Lamps are classified by hue, saturation and brightness together with the housing geometry. Consecutive agreeing frames are required before a color is used. On green the planner estimates when the \emph{rear} of the vehicle will cross the line, including slowdowns in the turn, and stops if this would fall outside the expected green interval. The decision is made at the last point where a comfortable stop is possible.

\para{Sensor health.} For each sensor we track the time since its source timestamp last advanced. This separates delayed or intermittently dropped data, which still advances and only lowers the speed limit, from a frozen stream. A freeze starts precautionary braking and is confirmed as a fault after 1.15\,s.

\subsection{Behavior Selection}
\label{sec:selector}
Each behavior $i$ has a trigger $c_i(S_t)$. The selected behavior is
\begin{equation}
b_t = \min\{\, i \mid c_i(S_t) = 1 \,\},
\label{eq:select}
\end{equation}
so a lower index has higher priority (\cref{tab:behaviors}). Route following has no trigger and is always available. A maneuver keeps its own progress, and its trigger stays true until the maneuver has finished or has failed. A fault can interrupt any other behavior. The order reflects urgency: sensor faults take precedence over all other tasks, and a blocked route must be resolved before the destination can be reached.

\begin{table}[t]
\centering\small
\caption{\textbf{Driving behaviors and triggers} in order of priority.}
\label{tab:behaviors}
\setlength{\tabcolsep}{3.5pt}
\begin{tabular}{@{}clp{4.75cm}@{}}
\toprule
$i$ & Behavior & Trigger \\
\midrule
1 & Fault pull-over & frozen sensor stream confirmed \\
2 & Closure detour & static row across the full carriageway \\
3 & Narrow passage & standoff with a stopped vehicle between parallel rows of obstacles \\
4 & Work-zone entry & stopped before a barrier with a parallel open lane \\
5 & Parking & parking task received \\
6 & Route following & always available \\
\bottomrule
\end{tabular}
\end{table}

\begin{table}[t]
\centering\small
\caption{\textbf{Planning and control procedure.}}
\label{tab:step}
\renewcommand{\arraystretch}{1.08}
\begin{tabular}{@{}rp{7.35cm}@{}}
\toprule
1 & Update pose, obstacles, work-zone edges, signal state and sensor health to obtain $S_t$ \\
2 & Select $b_t$ by \cref{eq:select} \\
3 & \textbf{if} $b_t \in \{2, 6\}$ and no reversing is needed \\
4 & \quad Choose $d^*$ on $\Gamma$, evaluate all speed limits and take the lowest as $v^*$ \\
5 & \quad Steer by pure pursuit and track $v^*$ \\
6 & \textbf{else} \\
7 & \quad If there is no path $\tau$ or it is blocked, stop and plan with templates, then Hybrid A* \\
8 & \quad Accept $\tau$ only if the swept body is clear \\
9 & \quad Track $\tau$ in the gear of the current segment \\
10 & Log $b_t$, the binding limit and the command \\
\bottomrule
\end{tabular}
\end{table}

\Cref{tab:step} summarizes the procedure executed at each time step. The controller always returns a command. While a maneuver is being planned, which can exceed the duration of a time step, the vehicle is held at rest.

\subsection{On-Road Planning}
Route following and the closure detour share this planner. The reference path $\Gamma(s)$ is the nominal route, or a new route after a closure. Obstacles are projected to Frenet coordinates $(s,d)$.

\para{Lateral offset.} When the vehicle is held up by a static obstacle, candidate offsets are sampled every 0.2\,m inside the drivable corridor. For each candidate the free distance $L(d)$ is measured with the vehicle width plus a margin. Candidates must gain at least 8\,m over the current lane and have no obstacle alongside or behind. The choice is
\begin{equation}
d^* = \arg\max_d\; \min\bigl(L(d),\,40\bigr) - 4\,|d| ,
\end{equation}
which prefers long free distance and small deviation. In a work zone the target offset follows the detected edge $E_t$ instead.

\para{Target speed.} Each constraint imposes an upper bound on speed, and the minimum is applied:
\begin{equation}
v^* = \min\{v_\text{cruise},\, v_\text{curve},\, v_\text{light},\, v_\text{lead},\, v_\text{yield},\, \ldots\}.
\label{eq:speed}
\end{equation}
Here $v_\text{cruise}=8$\,m/s and $v_\text{curve}=\sqrt{a_\text{lat}/\kappa}$ with $a_\text{lat}=2.2$\,m/s$^2$ and $\kappa$ the largest curvature ahead. For a lead object at gap $g$ with speed $v_l$,
\begin{equation}
v_\text{lead} = \sqrt{v_l^2 + 2a\max(g - g_0 - T v_l,\,0)},
\end{equation}
with $a=2$\,m/s$^2$, headway $T=1$\,s and standstill gap $g_0$ between 2.0 and 2.6\,m in normal driving. For crossing traffic, each moving track is extrapolated at constant velocity for 4\,s. If it enters the ego corridor at time $t_c$, the vehicle proceeds only when it can clear the conflict zone more than 0.5\,s earlier, or when braking would leave it inside that zone. Otherwise $v_\text{yield}$ brings it to rest before the conflict. The name of the binding constraint is logged with each command, so that a stop can be attributed to a specific term of \cref{eq:speed}.

\para{Closure detour.} A static row that spans the carriageway and persists for 2\,s is treated as a closure. The lane sections at that location are removed from $G$, and Dijkstra's algorithm finds a route that turns off at a junction and rejoins the original route. If the junction is already behind the vehicle, it stops, confirms the closure again, and reverses along its own recorded trail before taking the new route. Reusing the trail is safe with respect to static objects, since the vehicle has just driven it.

\subsection{Low-Speed Maneuvers}
\label{sec:maneuver}
Fault pull-over, narrow passage, work-zone entry and parking require reverse motion or small clearances. They share the maneuver templates, the search and the footprint check.

\para{Two-arc templates.} A parallel bay is entered with two arcs of equal radius $R$ and opposite curvature. For lateral displacement $D$ each arc spans
\begin{equation}
\phi = \arccos\!\left(1 - \frac{D}{2R}\right).
\end{equation}
Radii up to 7\,m and nine end positions along the bay are enumerated. Each candidate is scored by its smallest clearance $c$, its offset $x_f$ from the bay center and its radius, $10\min(c,0.6) - |x_f| - 0.3R$, and is discarded if $c<0.12$\,m. For a fault, forward entry with two different radii is tried first, because it avoids a stop beyond the bay.

\para{Hybrid A*.} When the start pose is not suitable for a template, we search over $(x,y,\psi)$ and driving direction with 0.5\,m motion primitives and a cost for each change of direction. The scheme is implemented in a general version and a version for passing bays. The general version, used for work-zone entry, tests the vehicle rectangle against nearby LiDAR points at every step. The passing-bay version uses seven steering values in each direction and heading steps of 0.02\,rad. It rasterizes obstacles at 4\,cm in the vehicle frame and dilates them by the vehicle rectangle, so that a collision query reduces to a table lookup. It stops after 18\,000 states, and a second attempt relaxes the margin slightly.

\begin{figure}[t]
\centering
\includegraphics[width=\columnwidth]{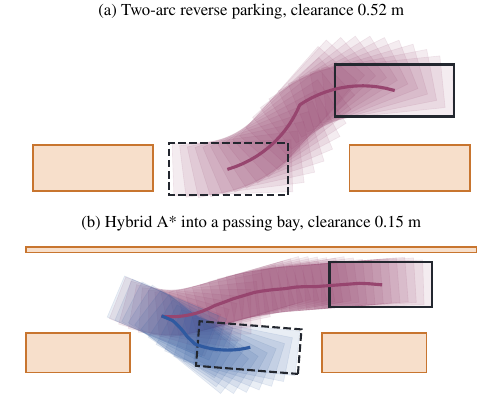}
\caption{\textbf{Maneuver planner output} on constructed layouts. Purple and blue denote reverse and forward motion, orange boxes denote obstacles, and solid and dashed outlines denote the start and end poses.}
\label{fig:maneuvers}
\end{figure}

\para{Swept-footprint check.} Raster queries only prune the search. A passing-bay path is accepted only after the vehicle rectangle has been swept along all of its poses against the raw LiDAR points. While the vehicle moves, a new obstacle on the remaining path stops it and triggers replanning. \Cref{fig:maneuvers} shows example outputs.

\para{Use by behavior.} \emph{Fault pull-over} looks for a gap between parked vehicles, prefers the bay that can be entered soonest, stops, and rejoins the route once all streams have recovered. \emph{Narrow passage} is recognized from roughly parallel rows of obstacles on both sides of the lane. If the vehicle faces a stopped car inside it, it backs along its trail to a bay, waits for the other car to pass and drives out. \emph{Work-zone entry} reverses a short distance when the vehicle has stopped too close to a barrier to steer around it. \emph{Parking} checks that the assigned bay is still empty before entering and moves to the next candidate if it is occupied.

\subsection{Control}
On-road steering is pure pursuit with look-ahead $\operatorname{clip}(2.8+0.35v,\,3,\,11)$\,m. The commanded curvature is $\kappa = 2y_L/L^2$, with $y_L$ the lateral position of the look-ahead point and $L$ its distance. The steering command is $\delta=\kappa/k_\delta$. The gain $k_\delta$ is unknown in advance and is estimated online from yaw rate, speed and the previous command with an exponential moving average.

Speed control uses $a = \operatorname{clip}(1.2\,(v^*-v)+a_\text{ff},\,-8,\,3)$ with an integral term on throttle. Changes of throttle, and of brake in non-emergency stops, are rate-limited for comfort. Emergency stops bypass the limiter. Maneuver paths are tracked at the rear axle with an equal blend of pure pursuit and reference curvature, and a speed cap that falls with the remaining distance.

In work zones, the steering command is refined by a short rollout. Up to nine commands around the nominal value are simulated up to 8\,m ahead. An alternative command is adopted only if it increases clearance to the observed row, stays on observed ground inside the road, and keeps its advantage when the steering gain is 12\,\% higher than estimated.

\section{Experiments}
\subsection{Official Finals Results}
\begin{table*}[t]
\centering\small
\caption{\textbf{Official results on the hidden finals map.} Case scores of the final submission by level and scenario scores of both submissions. Failed cases are underlined in red; dashes denote levels not run after an earlier failure. Collisions and red-light violations are summed over the evaluated levels of the final submission.}
\label{tab:official}
\setlength{\tabcolsep}{6pt}
\begin{tabular}{@{}llccccccrrcc@{}}
\toprule
& & \multicolumn{5}{c}{Final submission, case score} & & \multicolumn{2}{c}{Scenario score} & & \\
\cmidrule(lr){3-7}\cmidrule(lr){9-10}
& Scenario & L1 & L2 & L3 & L4 & L5 & Passed & First & Final & Collisions & Red lights \\
\midrule
S1 & Opposing left turn & 95.2 & 95.3 & 94.7 & 65.5 & 65.1 & 5/5 & 32.7 & 78.7 & 2 & 0 \\
S2 & Lane-change negotiation & 94.4 & 95.0 & 95.6 & 95.7 & 94.2 & 5/5 & 94.6 & 95.0 & 0 & 0 \\
S3 & Narrow-road meeting & 97.0 & 96.2 & 95.9 & 94.8 & \fail{39.8} & 4/5 & 3.7 & 79.0 & 0 & 0 \\
S4 & Road-closure detour & 61.7 & 62.1 & 62.9 & 74.6 & 60.2 & 5/5 & 49.1 & 64.8 & 1 & 8 \\
S5 & Work-zone guidance & \fail{72.6} & -- & -- & -- & -- & 0/5 & 6.5 & 7.3 & 0 & 0 \\
S6 & Alternative parking & 96.0 & 95.7 & 96.1 & 96.3 & 95.5 & 5/5 & 74.9 & 95.9 & 0 & 0 \\
S7 & Localization drift & 98.5 & 98.1 & 94.7 & \fail{70.4} & -- & 3/5 & 60.9 & 61.1 & 0 & 0 \\
S8 & Timing degradation & 95.7 & 94.4 & 95.7 & 96.1 & 95.8 & 5/5 & 91.8 & 95.6 & 0 & 0 \\
S9 & Occluded pedestrian & 96.6 & 97.2 & 96.7 & 96.9 & 97.3 & 5/5 & 92.7 & 97.0 & 0 & 0 \\
S10 & Fault stop and recovery & 83.7 & 82.6 & 83.5 & 82.4 & 81.3 & 5/5 & 51.4 & 82.5 & 0 & 0 \\
\midrule
\multicolumn{7}{@{}l}{Average scenario score} & & 55.8 & 75.7 & & \\
\multicolumn{7}{@{}l}{Long route} & & 70.7 & 71.4 & 0 & 1 \\
\multicolumn{7}{@{}l}{Capability boundary $Q$} & & 47.9 & 65.4 & & \\
\multicolumn{7}{@{}l}{\textbf{Total}} & & 79.25 & \textbf{85.50} & & \\
\bottomrule
\end{tabular}
\end{table*}

\Cref{tab:official} lists both submissions. The final submission passed 42 of 45 evaluated cases, compared with 32 of 38 for the first, and completed all levels in seven scenarios, up from four. The total rose from 79.25 to 85.50. The largest gains came in S3 (3.7 to 79.0), S1 (32.7 to 78.7), S10 (51.4 to 82.5) and S6 (74.9 to 95.9).

\para{Changes between submissions.} The first submission failed S3 at L1. The final version measures where the row of parked vehicles really ends before it turns out of the passage, and checks the estimated speed of an approaching car against its nearest measured point. The tracker had sometimes reported such a car as receding, which delayed yielding. For traffic lights, crossing is now judged by the rear of the vehicle. Signals are also obeyed on the way to a parking bay, and the red-light violation that the first submission incurred at every S6 level no longer occurs. For S10, the bay that can be entered soonest is preferred. These changes were submitted together, so the official scores do not isolate their individual effects.

\para{Comfort.} In the 32 cases passed by both submissions, the mean comfort score rose from 62.0 to 73.3 and the mean case score from 86.6 to 90.9, while the mean base score was nearly unchanged (97.5 and 97.4).

\begin{table}[t]
\centering\small
\caption{\textbf{Long-route results of the final submission.} Events are listed in driving order.}
\label{tab:long}
\begin{tabular}{@{}llrl@{}}
\toprule
Event & Result & Score & Note \\
\midrule
S8 & passed & 95.3 & no violation \\
S4 & passed & 75.2 & 1 red-light violation \\
S9 & passed & 96.0 & no violation \\
S6 & failed & 17.9 & blocked while parking \\
\midrule
\multicolumn{4}{@{}l}{S1, S2, S3, S5, S7, S10: not reached} \\
\bottomrule
\end{tabular}
\end{table}

\para{Long route.} The vehicle drove for 638\,s without a collision and passed three events (\cref{tab:long}). It was then blocked during parking and the run ended, leaving six events unreached. The first submission stopped at the same event. S6 was passed at all levels as a short case, which suggests that the arrival conditions on the long route contributed to the failure.

\subsection{Tests at Relocated Positions}
The two public 13\,km routes contain each event at a fixed position. To test the final version more widely, we moved official events to other positions on these routes and ran them in the finals simulator. These runs call the agent in-process instead of through the evaluation service. Their pass rates therefore cannot be converted into official scores.

\begin{table}[t]
\centering\small
\caption{\textbf{Results of the final version at relocated event positions.} \emph{Clean} denotes passed runs without collisions or red-light violations, and \emph{Sites} the number of distinct route positions. S1, S4 and S3 at L5 are not covered.}
\label{tab:local}
\begin{tabular}{@{}lrrrrr@{}}
\toprule
Scenario & Runs & Sites & Passed & Clean & Red lights \\
\midrule
S2 & 33 & 23 & 33 & 33 & 0 \\
S3 (L1--L4) & 86 & 55 & 86 & 83 & 3 \\
S5 & 3 & 3 & 3 & 3 & 0 \\
S6 & 52 & 22 & 52 & 51 & 1 \\
S7 & 37 & 31 & 36 & 36 & 0 \\
S8 & 35 & 29 & 35 & 34 & 1 \\
S9 & 36 & 26 & 36 & 32 & 5 \\
S10 & 35 & 16 & 35 & 33 & 2 \\
\midrule
Total & 317 & 174 & 316 & 305 & 12 \\
\bottomrule
\end{tabular}
\end{table}

\Cref{tab:local} summarizes 317 completed runs. No collisions occurred; 316 runs passed and 305 (96.2\,\%) were clean. Another 27 runs did not start because the event's objects could not be placed at the chosen position, and are excluded. The remaining violations are all red lights. In S10 the median time from fault to standstill in the bay was 17.4\,s (minimum 12.7\,s, maximum 135.5\,s, 35 runs), and the median parking time in S6 was 46.3\,s (49 runs).

We also compared the final version with an alternative build with different narrow-road, parking, detour and signal rules, using 282 paired runs with the same event, level and position. The final version was clean in 271 and the alternative in 267. Among the discordant pairs, five favored the final version and one favored the alternative, which is not significant in an exact sign test ($p=0.22$).

\para{Full routes.} The final version drove each public route three times. All six runs reached 99.99\,\% completion without a collision, with 1, 0 and 1 red-light violations on the first route and 1, 3 and 2 on the second. The hidden long route proved more difficult than the public routes.

\subsection{Work-Zone Classifier}
\Cref{tab:edge} compares feature sets for the patch classifier. Training and test data come from different towns. Labels are derived from the bounding boxes of simulated props and are used offline only. At the deployed threshold of 0.82, adding image features to LiDAR raises recall in both directions, and adding the road mask raises it further, while precision stays at 0.95 or higher. The test sets are small (33 and 6 frames), so the differences should be read as indicative. They also concern patches. The official S5 result shows that good patch recall does not guarantee the required clearance.

\begin{table}[t]
\centering\small
\caption{\textbf{Work-zone patch classification} on held-out towns at a threshold of 0.82. Construction patches account for 929 of 3648 samples in Town06 and 179 of 620 in Town03.}
\label{tab:edge}
\setlength{\tabcolsep}{4.5pt}
\begin{tabular}{@{}lcccc@{}}
\toprule
& \multicolumn{2}{c}{Test on Town06} & \multicolumn{2}{c}{Test on Town03} \\
\cmidrule(lr){2-3}\cmidrule(lr){4-5}
Features & Prec. & Recall & Prec. & Recall \\
\midrule
LiDAR & 0.951 & 0.863 & 1.000 & 0.911 \\
+ image & 0.950 & 0.885 & 1.000 & 0.961 \\
+ road mask & 0.953 & \textbf{0.918} & 0.994 & \textbf{0.983} \\
\bottomrule
\end{tabular}
\end{table}

\section{Failure Analysis and Limitations}
\para{Work zone (S5).} The vehicle completed the maneuver without a collision and received full marks for entering the zone, holding the lateral shift and returning to the lane. Clearance to the corridor boundary scored 14.1 of 20 points, below the required gate, so L1 failed and L2--L5 were not run. The lateral target keeps a fixed distance to a single detected edge. A planner that centers the vehicle between both edges, or treats the required clearance as a hard constraint, would address this directly.

\para{Interaction and drift.} S3 failed at L5 and S7 at L4, in both cases without a collision. The S3 case lasted 111\,s and ended with a base score of 55.7, which points to a standoff that was not resolved. In S7 the vehicle covered nearly the entire case but did not satisfy the completion criterion. S1 passed all levels, with a vehicle collision at both L4 and L5. The constant-velocity prediction in \cref{eq:speed} does not anticipate how an oncoming driver reacts to the ego vehicle, and the hardest levels appear to depend on such reactions.

\para{Red lights.} S4 passed every level but accumulated eight red-light violations. The detour can cross junctions from unusual directions and in reverse, where the relevant signal may lie outside the image. We consider this the most likely cause but have not confirmed it for each case.

\para{Continuous driving.} Four of ten events were reached on the hidden long route. Behaviors were developed mostly as separate cases. On a continuous route, residual state from earlier events, such as a pose offset or remembered obstacles, can affect later ones, which short cases do not reveal.

\para{Competition-specific logic.} Some parameters were tuned to the simulator. These include the assumed signal timing, the lamp geometry, a slow creep that avoids the evaluator's blocking timeout, a clearance test shaped after the evaluator's bounding boxes, and a timeout after which the vehicle leaves a signal it cannot read. Several rules are enabled only on long routes or when a fault task is announced. They are reasonable in the competition and unsuitable for a real vehicle. In addition, all results were obtained in a single simulator, the two official submissions are single runs, and we have no ablation that isolates the selector or the motion planners.

\section{Conclusion}
We presented a modular system for long-tail urban driving that selects behaviors from an explicit scene state and executes them with dedicated on-road and low-speed planners. The system received Second Prize at IVFC 2026 and passed all difficulty levels in seven of ten scenarios on the hidden finals map. The remaining failures concern insufficient clearance in work zones, reactive traffic in narrow roads, and transitions between events on a continuous route. They could be addressed through explicit clearance constraints in planning, interaction-aware prediction, and testing on complete routes throughout development.

\section*{Acknowledgments}
We thank the IVFC 2026 organizers for the simulation platform and evaluation. AI coding assistants (Claude and Codex) were used in software development and in drafting this manuscript. The authors reviewed the content and are responsible for it.

{\small
\bibliographystyle{unsrtnat}
\bibliography{refs}
}

\appendix
\section{Main Parameters}
\Cref{tab:param} lists the values used in all reported runs.

\begin{table}[h]
\centering\small
\caption{\textbf{Main system parameters.}}
\label{tab:param}
\setlength{\tabcolsep}{4pt}
\begin{tabular}{@{}p{5.6cm}r@{}}
\toprule
Parameter & Value \\
\midrule
\multicolumn{2}{@{}l}{\emph{Perception}} \\
Obstacle range used for planning & 45\,m \\
Obstacle height above ground & 0.30--2.8\,m \\
Clustering cell & 0.4\,m \\
Velocity fitting window & 1.0\,s \\
GNSS gate, base and growth & 0.30\,m, 0.012\,m/m \\
Work-zone patch size, threshold & 0.28\,m, 0.82 \\
Signal look-ahead & 48\,m \\
Fault confirmation & 1.15\,s \\
\midrule
\multicolumn{2}{@{}l}{\emph{On-road planning}} \\
Cruise speed & 8.0\,m/s \\
Lateral acceleration limit & 2.2\,m/s$^2$ \\
Comfortable, emergency braking & 2.0, 6.0\,m/s$^2$ \\
Lateral candidate spacing & 0.2\,m \\
Prediction horizon & 4.0\,s \\
\midrule
\multicolumn{2}{@{}l}{\emph{Low-speed maneuvers}} \\
Vehicle half length, half width & 2.45, 1.07\,m \\
Two-arc radius, upper limit & 7.0\,m \\
Two-arc minimum clearance & 0.12\,m \\
Motion primitive length & 0.5\,m \\
Heading step, passing-bay search & 0.02\,rad \\
State limit, passing-bay search & 18\,000 \\
\bottomrule
\end{tabular}
\end{table}
\end{document}